\documentclass[letterpaper]{article} 
\usepackage{aaai2027}  
\usepackage[hyphens]{url}  
\usepackage{graphicx} 
\usepackage{natbib}  
\usepackage{caption} 
\usepackage{algorithm}
\usepackage{algorithmic}
\usepackage{amsmath}
\usepackage{amssymb}
\usepackage{booktabs}
\usepackage{pifont}
\newcommand{\cmark}{\ding{51}}
\newcommand{\xmark}{\ding{55}}
\usepackage{newfloat}
\usepackage{listings}
\DeclareCaptionStyle{ruled}{labelfont=normalfont,labelsep=colon,strut=off} 
\floatstyle{ruled}
\newfloat{listing}{tb}{lst}{}
\floatname{listing}{Listing}

\usepackage{booktabs}

\title{PLD-Tooth: Prior-Guided Latent Diffusion for 3D Tooth Reconstruction from Panoramic Radiograph and Crown}
\author{
    Written by AAAI Press Staff\textsuperscript{\rm 1}\thanks{With help from the AAAI Publications Committee.}\\
    AAAI Style Contributions by Peter Patel Schneider,
    Sunil Issar,\\
    J. Scott Penberthy,
    George Ferguson,
    Hans Guesgen,
    Francisco Cruz\equalcontrib\corresponding,
    Marc Pujol-Gonzalez\equalcontrib\corresponding
}
\affiliations{
    \textsuperscript{\rm 1}Association for the Advancement of Artificial Intelligence\\

    1101 Pennsylvania Ave, NW Suite 300\\
    Washington, DC 20004 USA\\
    proceedings-questions@aaai.org
}

\title{PLD-Tooth: Prior-Guided Latent Diffusion for 3D Tooth Reconstruction from Panoramic Radiograph and Crown}
\author {
    Yaqian Liang\textsuperscript{\rm 1},
    Baidong Zhao\textsuperscript{\rm 1},
    Shaofeng Wang\textsuperscript{\rm 2,}\corresponding,
    Hongxia Deng\textsuperscript{\rm 1},
    Yanwen Guo\textsuperscript{\rm 1,\rm 3}
}
\affiliations {
    \textsuperscript{\rm 1} School of Computer Science and Technology, Taiyuan University of Technology, Taiyuan, China\\
    \textsuperscript{\rm 2}Beijing Stomatological Hospital, Capital Medical University, Beijing,  China\\
     \textsuperscript{\rm 3}State Key Laboratory of Novel Software Technology, Nanjing University, Nanjing, China\\
    liangyaqian@tyut.edu.cn, zhaobaidong0772@link.tyut.edu.cn,
    2939108747@ccmu.edu.cn, 
    denghongxia@tyut.edu.cn, ywguo@nju.edu.cn
}

\begin{document}

\maketitle

\begin{abstract}

Reconstructing accurate 3D tooth geometry from panoramic radiograph is clinically important yet highly challenging, as panoramic imaging provides ambiguous 2D projections with severe overlap and limited depth information. Existing methods typically learn a direct mapping from panoramic radiographs to 3D tooth shapes, making it difficult to recover anatomically plausible tooth geometries from such ambiguous observations. To address this challenge, we propose \textbf{PLD-Tooth}, a prior-guided latent diffusion framework for 3D tooth reconstruction conditioned on panoramic radiographs and observed crown geometry. Specifically, a Point Transformer-based variational autoencoder is first trained to learn a compact latent space of complete tooth shapes. A conditional latent diffusion model is then optimized within the learned latent space to generate patient-specific tooth representations, thereby decoupling anatomical prior learning from conditional reconstruction. 
Two parallel cross-attention branches independently incorporate radiographic and crown features into the denoising process to guide the generation of a patient-specific tooth latent representation. The generated latent is subsequently decoded into the complete 3D tooth.
Extensive experiments on a constructed single-tooth dataset and a clinical full-mouth dataset demonstrate that PLD-Tooth achieves the lowest Chamfer Distance and the best F1 and AUC scores, while producing more anatomically faithful tooth geometries.  
The code and dataset are available at \url{https://github.com/liang3588/PLD-Tooth}.
\end{abstract}


\section{Introduction}



Accurate 3D tooth-root morphology is essential for orthodontic diagnosis and treatment planning, as it provides critical information on tooth movement, root proximity, alveolar bone constraints, and root resorption risk.
While crown geometry can be conveniently and reliably acquired using intraoral scanners~\cite{Mangano2017IOS}, the tooth-root is embedded within the gingiva and alveolar bone and cannot be directly observed from surface scans.  
Cone-beam computed tomography (CBCT) provides volumetric information about dental roots~\cite{Kapila2011CBCT,Kapila2015CBCT}, but its routine use is often limited by radiation exposure, acquisition cost, and clinical indications. Compared with CBCT, panoramic radiography (PX) also contains clinically useful tooth-root information, including projected root contours, root length, and root curvature, while involving a lower radiation dose, lower acquisition cost, and broader availability in clinical practice. 
Consequently, reconstructing 3D tooth-root morphology from 2D panoramic radiographs offers a more accessible solution for 3D tooth assessment in digital orthodontics.

\begin{figure}
    \centering
    \includegraphics[width=0.9\linewidth]{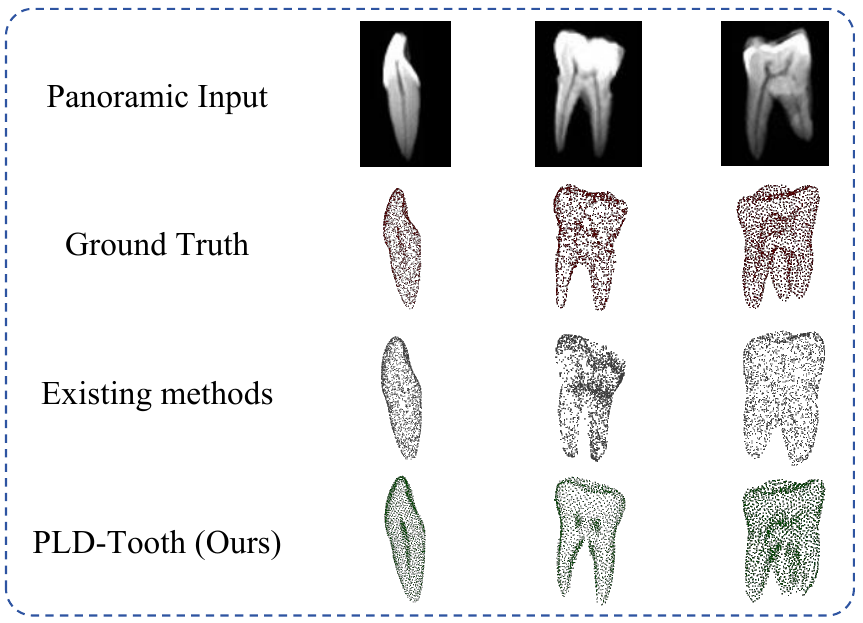}
 \caption{ 
Comparison of 3D tooth reconstruction results for teeth with different root anatomies. Compared with existing methods, PLD-Tooth recovers more anatomically plausible root morphology.}
    \label{fig:firsst}
\end{figure}

Reconstructing 3D shape from a single image  has attracted considerable attention in recent years. Representative methods, including Zero-1-to-3~\cite{Liu_2023_ICCV}, One-2-3-45~\cite{Liu2023One2345}, LRM~\cite{Hong2024LRM}, and Hunyuan3D~\cite{Hunyuan3D2025}  have demonstrated impressive  performance for general objects. Their success, however, largely relies on the rich texture, appearance, and geometric information available in conventional RGB images.

Inspired by these advances in general single-image  3D reconstruction,  several studies have begun to investigate tooth reconstruction from panoramic radiograph, such as X2Teeth~\cite{liang2020x2teeth},  PX2Tooth~\cite{ma2024px2tooth}, and Diff-TRGN~\cite{wang2025difftrgn}. 
Most existing methods formulate this task as a direct mapping from panoramic radiograph to 3D tooth geometry.  
Nevertheless, panoramic imaging compresses complex 3D dental anatomy into a single 2D projection, resulting in severe structural overlap and projection ambiguity, such that identical or highly similar radiographic appearances may correspond to multiple  distinct 3D tooth shapes.
Under such ambiguity, direct mapping methods are required to infer patient-specific tooth anatomy from incomplete observations. Without explicitly modeling anatomical shape priors, these methods tend to regress toward averaged solutions, often producing oversmoothed root surfaces, inaccurate root morphology, or anatomically implausible reconstructions, as illustrated in Fig.~\ref{fig:firsst}.


The observed crown provides patient-specific geometric cues unavailable from panoramic radiographs alone, including tooth scale, morphology, and orientation.
These cues constrain the possible root geometry and reduce the ambiguity inherent in single-view radiographic reconstruction.
In this way, accurate 3D tooth reconstruction should incorporate both panoramic radiograph and the crown geometry, as the two modalities provide complementary information. Diff-TRGN~\cite{wang2025difftrgn} presents an initial effort in this direction, which introduces a diffusion-based tooth generation framework conditioned on both panoramic radiograph and crown.
However, Diff-TRGN simultaneously learns the distribution of 3D tooth shapes and the mapping from multimodal conditions to tooth geometry within a single point-space diffusion process. Such entangled optimization may make it difficult to fully exploit prior information, thereby limiting the reconstruction performance.

To overcome this limitation, we propose \textbf{PLD-Tooth}, a prior-guided latent diffusion framework for tooth reconstruction  from panoramic radiograph and crown geometry.
PLD-Tooth adopts a two-stage learning strategy that decouples anatomical shape prior learning from condition-guided reconstruction. In the first stage,
a Point Transformer-based variational autoencoder (VAE)~\cite{kingma2014vae}  is trained to learn a compact latent space of complete-tooth shapes. In the second stage, a conditional latent diffusion model~\cite{Rombach_2022_CVPR} is trained within the learned latent space under the joint guidance of panoramic radiograph and 3D crown geometry. To better utilize multimodal information, two parallel cross-attention branches independently aggregate radiographic and 3D crown features into the latent diffusion, where the radiographic branch captures projected evidence of root morphology and the crown branch provides patient-specific geometric constraints. The predicted latent representation is subsequently decoded to reconstruct the complete 3D tooth. The main contributions of this paper are summarized as follows:

\begin{itemize}


\item We propose PLD-Tooth, a two-stage prior-guided latent diffusion framework for complete 3D tooth reconstruction from panoramic radiograph and  crown geometry. It first learns a compact anatomical representation of complete teeth and then performs multimodal condition-guided generation within this space.

\item  We design a dual-branch cross-attention mechanism that separately aggregates radiographic evidence and  crown geometry, providing complementary image and geometric guidance for complete-tooth latent generation.

\item We construct a novel single-tooth dataset comprising 5,227 distinct extracted teeth with paired  3D tooth models and synthetic panoramic radiographs. Extensive experiments on both the proposed dataset and a full-mouth clinical dataset demonstrate that PLD-Tooth consistently outperforms representative tooth reconstruction methods.

\end{itemize}





\section{Related Work}

\subsection{3D Tooth Reconstruction from Panoramic Radiograph}

Reconstructing 3D tooth geometry from panoramic radiograph is inherently ill-posed due to geometric distortion, overlap, and missing depth information. An early parametric approach~\cite{mazzotta2013from2dto3d} relies heavily on handcrafted shape priors and is therefore limited in capturing patient-specific morphological variations.

Recent learning-based methods have introduced more flexible image-to-3D formulations. X2Teeth~\cite{liang2020x2teeth} decomposes whole-cavity reconstruction into tooth localization and individual shape estimation, while Oral-3D~\cite{song2021oral3d} incorporates dental-arch priors to improve structural consistency. 
DTR-Net~\cite{mei2023dtr} introduces a dual-space framework that recovers CBCT through segmentation-guided 3D generation in the image space and models tooth geometry using a continuous implicit function.
Occudent~\cite{park20233d} employs neural implicit representations to model tooth surfaces. PX2Tooth~\cite{ma2024px2tooth} first segments individual teeth from panoramic radiographs and then transforms random point clouds into 3D tooth shapes under the guidance of the segmented image features.
Diff-TRGN~\cite{wang2025difftrgn} is the most relevant method to our work. It  introduces a diffusion-based tooth reconstruction framework  from both panoramic radiographs and crown geometry. 
Although Diff-TRGN utilizes multimodal information, simultaneously optimizing condition-guided generation and anatomically plausible 3D tooth reconstruction may hinder the effective utilization of prior information.
In contrast, our method first learns a complete-tooth geometric prior and subsequently performs condition-guided generation in the latent space, thereby decoupling anatomical prior learning from radiograph-conditioned reconstruction.

\begin{figure*}
    \centering
    \includegraphics[width=0.95\linewidth]{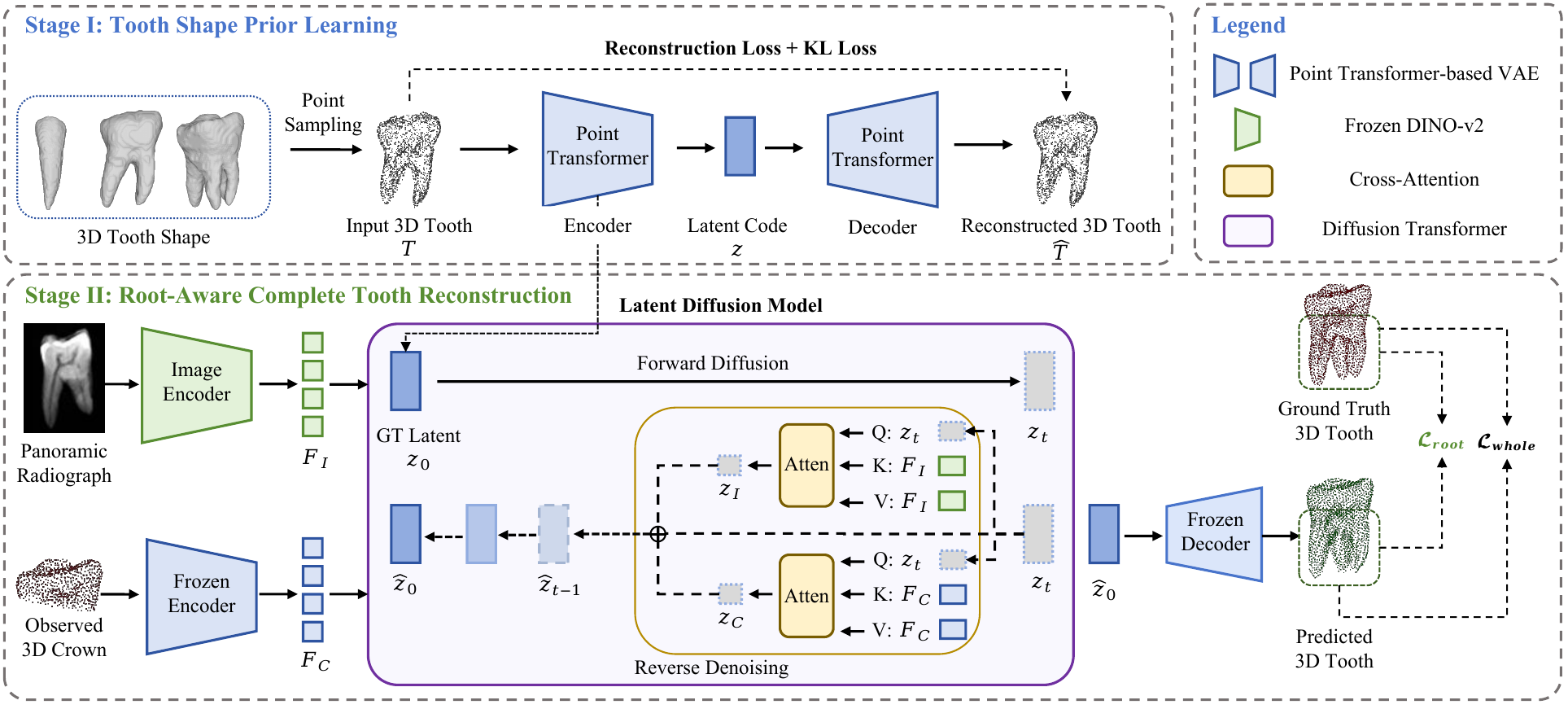}
    \caption{Overview of the proposed PLD-Tooth framework. Stage I employs a Point Transformer-based VAE to learn a compact latent prior of realistic complete-tooth shapes. Stage II performs conditional latent diffusion in the learned latent space, where panoramic radiograph features and observed crown geometry are incorporated through separate cross-attention modules to guide latent denoising. The predicted latent representation is decoded by the frozen VAE decoder to reconstruct the complete tooth.
    }
    \label{fig:FRAMEWORK}
\end{figure*}

\subsection{Single-Image 3D Reconstruction and Generation}

Recovering 3D geometry from a single image is a fundamental  task in computer vision. Early learning-based methods mainly relied on explicit surface deformation or implicit representations. Pixel2Mesh~\cite{wang2018pixel2mesh} progressively deforms a template mesh according to image features, while DISN~\cite{xu2019disn} combines global and local image features with implicit surface prediction. PIFu~\cite{saito2019pifu} further introduces pixel-aligned implicit functions to establish local correspondences between image observations and 3D surface points.

Subsequent studies improve single-image reconstruction by generating intermediate geometric observations rather than directly predicting the final 3D shape. For example, Wonder3D~\cite{long2024wonder3d} applies diffusion in the image space to synthesize multi-view normal and color images, which provide complementary cues for  geometry recovery.
Beyond  image-space generation, diffusion models have also been explored for directly modeling 3D representations. Representative methods perform diffusion in point-cloud or point-voxel space~\cite{luo2021diffusion,zhou20213d}, while LION~\cite{zeng2022lion} operates in a learned latent point space. For single-image reconstruction, SPAR3D~\cite{huang2025spar3d} generates a sparse point cloud before reconstructing a detailed mesh. Meanwhile, Splatter Image~\cite{szymanowicz2024splatter} predicts Gaussian primitives, demonstrating the efficiency of explicit 3D representations. Together, these studies highlight complementary pathways from image observations to efficient 3D reconstruction.


However, most existing approaches are developed for natural images, where substantial geometric information can be inferred from visible appearance. Panoramic radiographs provide only distorted and overlapping projections, while critical root structures may be weakly visible or entirely ambiguous. Therefore, directly mapping radiographic appearance to 3D geometry remains nontrivial. To address this limitation, we first learn a latent prior of realistic tooth shapes and perform conditional generation using  guidance from panoramic radiographs and observed crown geometry.

\section{Method}

\subsection{Overview}

In this paper, we propose PLD-Tooth, a prior-guided latent diffusion framework for 3D tooth reconstruction. Given a panoramic radiograph and the corresponding observed 3D crown point cloud, our goal is to reconstruct the complete tooth while placing particular emphasis on the unknown root region. The proposed framework follows a two-stage learning strategy.
In Stage I, a Point Transformer-based variational autoencoder is trained on complete 3D teeth to learn a compact shape space. In Stage II, a conditional latent diffusion model generates a patient-specific complete-tooth representation under the joint guidance of radiographic and crown features. During the denoising process, the latent representation independently attends to radiographic and crown tokens through two parallel cross-attention branches. The generated latent representation is decoded to reconstruct the complete 3D tooth point cloud by the frozen Stage-I decoder.

\subsection{Stage I: Tooth Shape Prior Learning}
Direct diffusion modeling and iterative sampling in point-cloud space are computationally expensive and difficult to optimize.
We therefore employ a Point Transformer~\cite{Zhao_2021_ICCV}-based VAE to learn a compact latent space, enabling the subsequent diffusion model to generate tooth geometry in a more efficient representation space. Rather than learning from isolated roots, we construct the latent prior using complete 3D teeth, which preserve the anatomical relationship between the crown and root and provide stronger structural constraints for tooth reconstruction.

Given a complete tooth point cloud $T \in \mathbb{R}^{N_t \times 3}$, the encoder estimates the mean and standard deviation of the latent distribution, $(\mu,\sigma)=E(T)$. A latent code $z$ is then sampled  using the reparameterization trick:
\begin{equation}
z=\mu+\sigma\odot\epsilon,
\qquad
\epsilon\sim\mathcal{N}(0,I).
\end{equation}

The sampled latent code is subsequently decoded to reconstruct the complete tooth point cloud:
\begin{equation}
\hat{T}=D(z),
\end{equation}
where $E(\cdot)$ and $D(\cdot)$ denote the Point Transformer-based encoder and decoder, respectively.

\subsection{Stage II:  Conditional Tooth Reconstruction}

\subsubsection{Radiograph and Crown Feature Encoding.}

Our constructed single-tooth dataset provides paired tooth-specific radiographic images and corresponding 3D crown point clouds. 
This enables direct extraction of radiographic and geometric conditions without an additional tooth segmentation module.
Specifically, the panoramic radiograph provides image evidence related to the hidden root anatomy, while the crown supplies patient-specific geometric information. These complementary conditions jointly guide the generation of a complete-tooth latent representation.

For the radiographic condition, we employ a frozen DINOv2~\cite{oquab2024dinov2} image encoder to extract a global image token
$f_I \in \mathbb{R}^{768}$ and a set of local patch tokens
$P_I \in \mathbb{R}^{N_p \times 768}$, where $N_p$ denotes the number of patches.
The global token and patch tokens are separately projected into a common embedding space using linear layers followed by layer normalization, and then concatenated to form the radiographic condition tokens $F_I$.

For the geometric condition, the observed crown point cloud $C$ is processed by the frozen  encoder pretrained in Stage I to extract crown feature tokens $F_C$. The pretrained encoder provides a geometry-aware representation of the observed crown, capturing patient-specific crown morphology, scale, and spatial configuration. These tokens serve as geometric guidance for conditional latent generation.

\subsubsection{Conditional Latent Diffusion.}

Based on the complete-tooth latent prior learned in Stage I, we introduce a conditional latent diffusion model to generate anatomically plausible tooth representations conditioned on the panoramic radiograph and the observed crown.

Let $z_0$ denote the latent representation of the ground-truth complete tooth obtained by the frozen Stage-I encoder. Following the standard denoising diffusion probabilistic formulation~\cite{ho2020denoising}, Gaussian noise is added to $z_0$ through the forward diffusion process:
\begin{equation}
z_t
=
\sqrt{\bar{\alpha}_t}z_0
+
\sqrt{1-\bar{\alpha}_t}\epsilon,
\qquad
\epsilon\sim\mathcal{N}(0,I),
\end{equation}
where $t$ denotes the diffusion timestep and $\bar{\alpha}_t$ is the cumulative noise coefficient.

The denoising network is implemented as a Transformer-based conditional latent diffusion model. Within each Transformer block, two parallel cross-attention branches enable the latent token to independently aggregate information from the radiographic and crown condition tokens.
The image-attention branch uses the latent representation as the query and attends to the radiographic condition tokens $F_I$, producing an image-conditioned feature $z_I$. 
Similarly, the crown-attention branch attends to the crown condition tokens $F_C$ and produces a crown-conditioned feature $z_C$. 
Their outputs are subsequently integrated through weighted residual connections:
\begin{equation}
z'
=
z+\alpha z_I+\beta z_C,
\end{equation}
where $z$ denotes the latent representation entering the current Transformer block, and $\alpha=\beta=0.5$. 
The updated representation $z'$ is then passed to the subsequent Transformer block, and the final layer predicts the clean complete-tooth latent vector $\hat{z}_0$. 

The predicted latent representation is decoded by the frozen Stage-I decoder to reconstruct the complete tooth point cloud:
\begin{equation}
\hat{T}=D(\hat{z}_0),
\end{equation}
where $D(\cdot)$ denotes the Point Transformer decoder pretrained in Stage I and frozen during Stage-II training. Although the decoder reconstructs the complete tooth, the clinically unknown root region is explicitly constrained through a root-aware geometric loss.

During inference, DDIM sampling~\cite{song2021denoising} starts from Gaussian noise and progressively generates the complete-tooth latent representation $\hat{z}_0$, which is subsequently decoded into the complete 3D tooth.
 
\subsection{Loss Functions}
\label{sec:loss}

The proposed framework is optimized in two stages.

\noindent
\textbf{Stage I.} The objective of Stage I is to learn a compact latent representation of complete tooth geometry using a point-based VAE. Given a ground-truth complete tooth point cloud $T$ and its reconstruction
$\hat{T}$, the reconstruction loss is defined by the bidirectional Chamfer
Distance:
\begin{equation}
\begin{aligned}
\mathcal{L}_{\mathrm{rec}}
&=
\mathcal{L}_{\mathrm{CD}}(T,\hat{T}) \\
&=
\frac{1}{N}
\sum_{t\in T}
\min_{\hat{t}\in \hat{T}}
\|t-\hat{t}\|_2^2 +
\frac{1}{M}
\sum_{\hat{t}\in \hat{T}}
\min_{t\in T}
\|\hat{t}-t\|_2^2.
\end{aligned}
\end{equation}
where $N$ and $M$ denote the numbers of points in $T$ and $\hat{T}$, respectively. 

To regularize the latent space and encourage a smooth latent distribution, a KL-divergence regularization term is further adopted:
\begin{equation}
\mathcal L_{KL}
=
D_{\mathrm{KL}}
\left(
q(z|T)\|\ p(z)
\right),
\qquad
p(z)=\mathcal{N}(0,I),
\end{equation}
where $q(z|T)$ denotes the latent distribution estimated by the encoder, and $p(z)$ denotes the standard Gaussian prior.

The overall Stage-I loss is as follows: 
\begin{equation}
\mathcal{L}_{\mathrm{stageI}}
=
\mathcal{L}_{\mathrm{rec}}
+
\omega
\mathcal{L}_{\mathrm{KL}},
\end{equation}
where $\omega$ is set to $1\times10^{-4}$.

\noindent
\textbf{Stage II.}
In Stage II, the conditional latent diffusion model is optimized to predict the clean complete-tooth latent representation. Given the ground-truth latent vector $z_0$ extracted by the frozen Stage-I encoder, the latent diffusion loss is defined as:
\begin{equation}
\mathcal{L}_{\mathrm{diff}}
=
\left\|
z_0-\hat{z}_0
\right\|_2^2,
\end{equation}
where $\hat{z}_0$ denotes the clean latent representation predicted by the conditional diffusion model.

The predicted latent representation is decoded by the frozen Stage-I decoder to reconstruct the complete tooth point cloud $\hat{T}$. To directly constrain the overall tooth geometry, we employ a whole-tooth reconstruction loss:
\begin{equation}
\mathcal{L}_{\mathrm{whole}}
=
\mathcal{L}_{\mathrm{CD}}(T,\hat{T}).
\end{equation} 

In addition, we introduce a root-aware geometric loss $\mathcal{L}_{\mathrm{root}}$ to explicitly constrain root morphology:
\begin{equation}
\mathcal{L}_{\mathrm{root}}
=
\mathcal{L}_{\mathrm{CD}}(X,\hat{X}),
\end{equation}
where $X$ denotes the ground-truth root point cloud and
$\hat{X}$ is the corresponding predicted root region obtained
from $\hat{T}$ via nearest-region assignment. The assignment
relies on ground-truth anatomical regions only during training
and evaluation, and is not required during inference.

The overall Stage-II loss is formulated as:
\begin{equation}
\mathcal{L}_{\mathrm{stageII}}
=
\mathcal{L}_{\mathrm{diff}}
+
\lambda_{\mathrm{whole}}
\mathcal{L}_{\mathrm{whole}}
+
\lambda_{\mathrm{root}}(e)
\mathcal{L}_{\mathrm{root}},
\end{equation}
where $\lambda_{\mathrm{whole}}=0.1$, and $\lambda_{\mathrm{root}}(e)$ denotes an epoch-dependent weight, whose scheduling strategy is described in the implementation details.

\section{Experimental Results}
 
\subsection{Experimental Setup}

\begin{figure}
    \centering
    \includegraphics[width=0.95\linewidth]{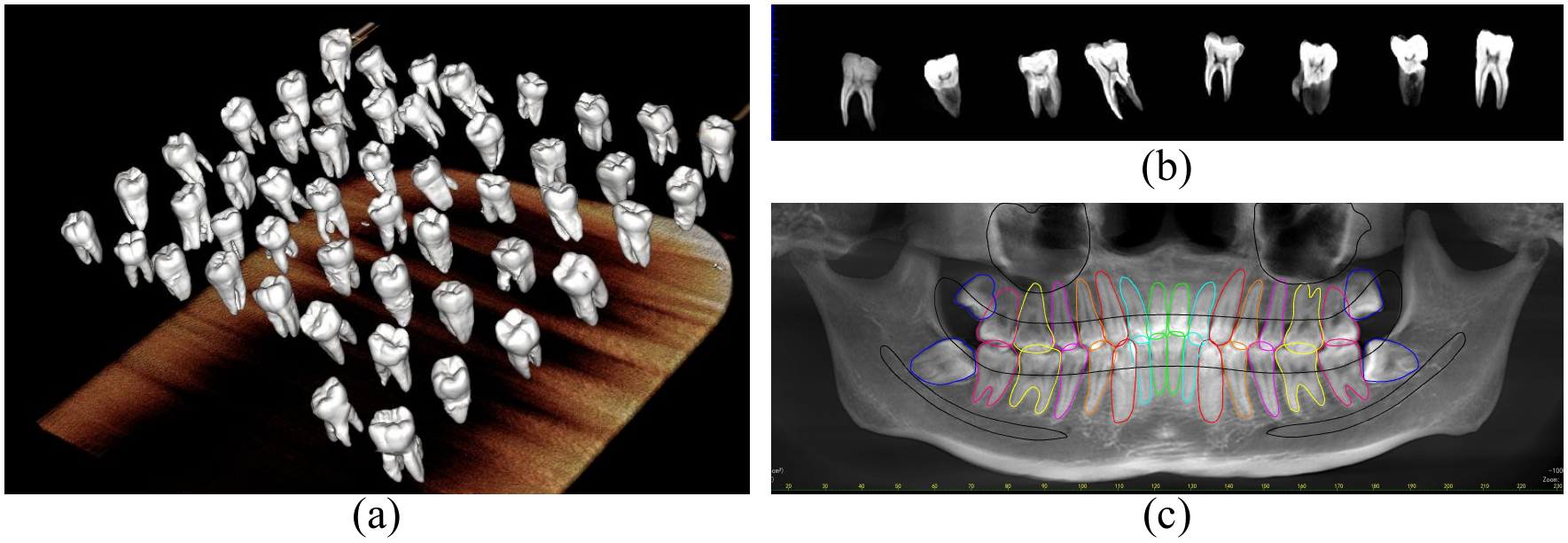}
  \caption{Overview of the  datasets.
(a) High-resolution CBCT scans of extracted teeth.
(b) Synthetic panoramic radiographs generated from the CBCT volumes.
(c) Panoramic radiograph from the full-mouth clinical dataset.}
    \label{fig:dataset}
\end{figure}

\noindent
\textbf{Datasets and Preprocessing.}
We conduct experiments on two datasets, as illustrated in Fig.~\ref{fig:dataset}. 
The first is our constructed \emph{single-tooth dataset}, containing 5,227 independent extracted teeth, each paired with a complete 3D tooth model and a corresponding synthetic panoramic radiograph. The complete tooth models are reconstructed from high-resolution CBCT scans, while the panoramic radiographs are generated using the commercial software SmartVPro (Smart V 2.0, Beijing Langshi Instruments Co., Ltd., Beijing, China)~\cite{Lu2022}.
The second is the \emph{full-mouth dataset}, which contains 54 subjects with paired panoramic radiographs, intraoral scans, and CBCT volumes, yielding 1,424 tooth-level samples. The complete tooth models reconstructed from the CBCT volumes are used as the ground truth.
Because intraoral scans are unavailable for the single-tooth dataset and are not registered to the corresponding CBCT-derived tooth models in the full-mouth dataset, we simulate the crown input for both datasets by retaining the coronal 35\% of each complete tooth along its estimated longitudinal axis.

\noindent
\textbf{Implementation Details.}
The proposed framework is implemented in PyTorch and trained on a single NVIDIA RTX PRO 6000 GPU. Each complete tooth is uniformly sampled into 2,048 points before being fed into the network.
The framework is trained in two stages. In Stage I, the Point Transformer-based VAE is trained for 100 epochs using the Adam optimizer with a batch size of 16 and an initial learning rate of $1\times10^{-4}$. In Stage II, the pretrained encoder and decoder are frozen, while a Transformer-based  latent diffusion model is trained for 100 epochs using the AdamW optimizer with the same batch size and learning rate. $\lambda_{\mathrm{root}}(e)$ is set to 0 during the first 10 epochs, linearly increased to 0.1 from epoch 10 to epoch 30, and kept fixed thereafter.

\noindent
\textbf{Evaluation Metrics.}
All reconstructed teeth are evaluated against the corresponding ground-truth teeth in the normalized coordinate system. We report Chamfer Distance (CD), Earth Mover’s Distance (EMD), Hausdorff Distance (HD), F1-score, and AUC. All distance-based metrics are computed in normalized units, and CD is multiplied by 100 for readability. The F1-score is calculated using a distance threshold of 0.05. Root-level evaluation follows the same protocol for the corresponding root regions.

Additional experimental results are provided in the supplementary material.

\subsection{Tooth Reconstruction Performance}
 

To evaluate the effectiveness of the proposed PLD-Tooth, we compare it with four representative tooth reconstruction methods, including X2Teeth~\cite{liang2020x2teeth}, Occudent~\cite{park20233d}, PX2Tooth~\cite{ma2024px2tooth}, and Diff-TRGN~\cite{wang2025difftrgn}. Since the source codes of these methods are not publicly available, all baselines are re-implemented following their published descriptions and trained using the same dataset split, panoramic crops, point-cloud resolution, and evaluation protocol.

\subsubsection{Comparison on Single-Tooth Dataset.}

We first evaluate tooth reconstruction performance on the single-tooth dataset. In this experiment, tooth-specific crops from panoramic radiographs are directly used as inputs without introducing additional preprocessing steps, such as tooth segmentation, thereby ensuring a consistent evaluation protocol across all methods. It is noted that methods that do not incorporate crown geometry are evaluated using only the radiographic inputs, following their original settings.


Table~\ref{tab:singleresult} reports the quantitative comparison on the single-tooth dataset. For whole-tooth reconstruction, PLD-Tooth achieves the best CD, F1, and AUC, while obtaining competitive EMD and HD. 
These results demonstrate the effectiveness of anatomical priors and multimodal guidance.

\begin{figure}[!t]
    \centering
    \includegraphics[width=1\linewidth]{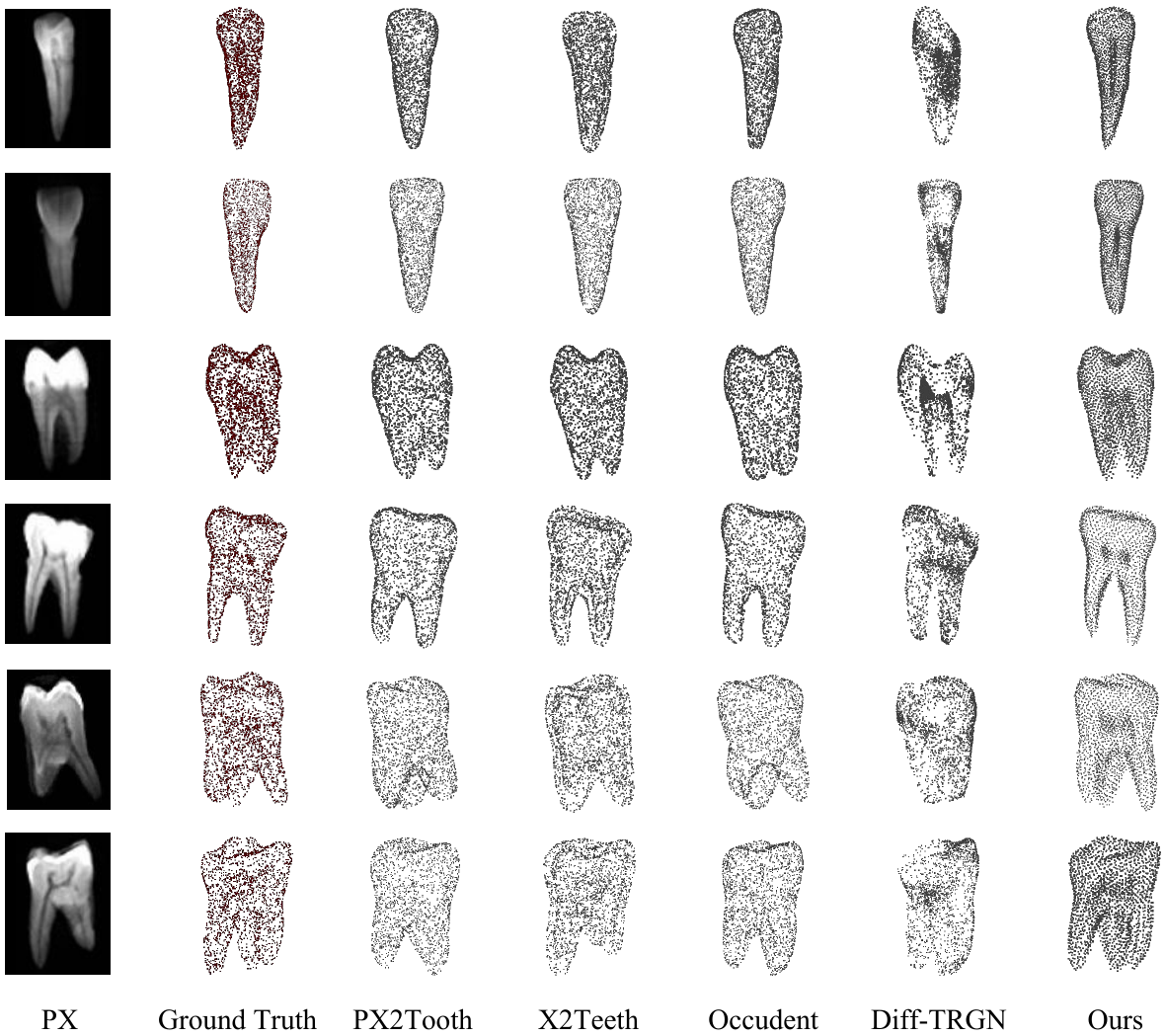}
    \caption{ Qualitative comparison of single-tooth reconstruction results, including representative teeth with single, double, and triple roots.
   }
    \label{fig:all}
\end{figure}

The qualitative results shown in Fig.~\ref{fig:all} further illustrate the advantages of the proposed method. Among the competing methods,  X2Teeth and Occudent generally recover the overall tooth morphology but tend to produce over-smoothed roots with limited local details. PX2Tooth directly predicts tooth point clouds from panoramic radiographs and is therefore more susceptible to the ambiguity in single-view projections. Diff-TRGN incorporates crown guidance into a diffusion-based framework but performs the diffusion process directly in point-cloud space. In contrast, PLD-Tooth performs conditional generation in a compact latent space learned from complete tooth geometry. By decoupling anatomical shape-prior learning from condition-guided reconstruction, the proposed two-stage framework produces more accurate and anatomically consistent tooth geometries.

Given the difficulty of root reconstruction, we further report root-specific metrics in the lower part of Table~\ref{tab:singleresult}. PLD-Tooth consistently achieves the best performance across all root-specific metrics, demonstrating the effectiveness of the proposed framework in recovering root morphology. The compact tooth-shape prior learned in Stage I, together with the complementary guidance from panoramic radiographs and crown geometry, enables the diffusion model to generate anatomically consistent root structures.

 \begin{table}[t]
\centering
\caption{Quantitative comparison on the single-tooth dataset. W and R denote the whole-tooth and root regions, respectively.}
\setlength{\tabcolsep}{1.55mm}
\begin{tabular}{l c c c c c c}
\toprule
Method & R & CD $\downarrow$ & EMD$\downarrow$ & HD$\downarrow$ & F1$\uparrow$ & AUC $\uparrow$\\
\midrule
X2Teeth   & W & 0.660 & \textbf{0.068} & \textbf{0.127} & 0.699 & 80.9 \\
Occudent  & W & 0.818 & 0.106 & 0.271 & 0.706 & 80.3 \\
PX2Tooth  & W & 1.035 & 0.112 & 0.294 & 0.624 & 77.1\\
Diff-TRGN      & W & 0.619 & 0.188 & 0.207 & 0.676 & 81.1 \\
PLD-Tooth       & W & \textbf{0.212} & 0.079 &  0.132 & \textbf{0.923} & \textbf{90.7} \\
\midrule
X2Teeth   & R & 0.717&0.099&0.211&0.690&80.3 \\
Occudent  & R &0.928& 0.100&0.257&0.698&79.4\\ 
PX2Tooth  & R & 1.189&0.105&0.283&0.609&75.7\\
Diff-TRGN      & R & 0.631&0.171&0.195&0.673&80.9\\
PLD-Tooth       & R & \textbf{0.238} & \textbf{0.067} & \textbf{0.125} & \textbf{0.903} & \textbf{89.8} \\
\bottomrule
\end{tabular}
\label{tab:singleresult}
\end{table}

\subsubsection{Generalization to the Full-Mouth Dataset.}

Furthermore, we evaluate the cross-dataset generalization of PLD-Tooth and the comparison methods on a clinical full-mouth dataset. All models trained on the single-tooth dataset are directly evaluated on the full-mouth dataset without additional fine-tuning. To obtain tooth-specific radiographic inputs, the corresponding tooth regions in the panoramic radiographs are manually annotated by experienced clinicians.   The quantitative results are reported in Table~\ref{tab:generalization}.

\begin{table}[!t]
\centering
\caption{Cross-dataset generalization on the full-mouth dataset.
CD$_r$ denotes root-region Chamfer Distance.}
\setlength{\tabcolsep}{1.3mm}
\begin{tabular}{lcccccc}
\toprule
Method & CD$\downarrow$ & CD$_r\downarrow$
& EMD$\downarrow$ & HD$\downarrow$
& F1$\uparrow$ & AUC$\uparrow$ \\
\midrule
X2Teeth   & 1.006 & 2.471 & 0.121 & 0.255 & 0.588 & 76.1 \\
Occudent  & 0.973 & 2.429 & \textbf{0.112} & \textbf{0.223} & 0.599 & 76.6 \\
PX2Tooth  & 1.353 & 1.823 & 0.156 & 0.252 & 0.605 & 77.8 \\
Diff-TRGN & 1.270 & 7.306 & 0.193 & 0.278 & 0.549 & 73.8 \\
PLD-Tooth & \textbf{0.776} & \textbf{1.075}
& \textbf{0.112} & 0.259 & \textbf{0.714} & \textbf{81.3} \\
\bottomrule
\end{tabular}
\label{tab:generalization}
\end{table}

\begin{table*}[t]
\centering
\caption{Ablation studies of the proposed framework.
$\mathrm{CD}_{r}$ denotes the Chamfer Distance
computed over the root region.}
\label{tab:ablation}
\setlength{\tabcolsep}{5pt}
\begin{tabular}{l|ccccc|ccccc|c}
\toprule
Method &
Space &
PX &
Crown &
Conditioning &
$\mathcal{L}_{\mathrm{root}}$ &
CD$\downarrow$ &
EMD$\downarrow$ &
HD$\downarrow$ &
F1$\uparrow$ &
AUC$\uparrow$ &
$\mathrm{CD}_{r}\downarrow$ \\
\midrule
Point Diffusion
& Point & \cmark & \cmark & Cross-Attn & \cmark
& 0.340 & 0.092 & 0.175 & 0.829 & 86.9 & 0.352 \\

Crown-only (w/o PX)
& Latent & \xmark & \cmark & Cross-Attn & \cmark
&0.242 & 0.087 & 0.141 & 0.908 &90.1 & 0.284 \\

PX-only (w/o Crown)
& Latent & \cmark & \xmark & Cross-Attn & \cmark
& 0.511 & 0.094 & 0.170 & 0.738 & 83.6 & 0.494 \\

Global Fusion
& Latent & \cmark & \cmark & Concat & \cmark
& 0.236 & 0.081 & 0.135 & 0.908 & 90.0 & 0.269 \\

w/o Root Loss
& Latent & \cmark & \cmark & Cross-Attn & \xmark
& 0.213 & 0.082 & 0.133 & 0.922 & 90.5 & 0.243 \\
\midrule
\textbf{Full Model (Ours)}
& Latent & \cmark & \cmark & Cross-Attn & \cmark
& \textbf{0.212} & 0.079 & 0.132
& \textbf{0.923} & \textbf{90.7}
& \textbf{0.238} \\
\bottomrule
\end{tabular}
\end{table*}


\begin{figure}[t]
    \centering
    \includegraphics[width=1\linewidth]{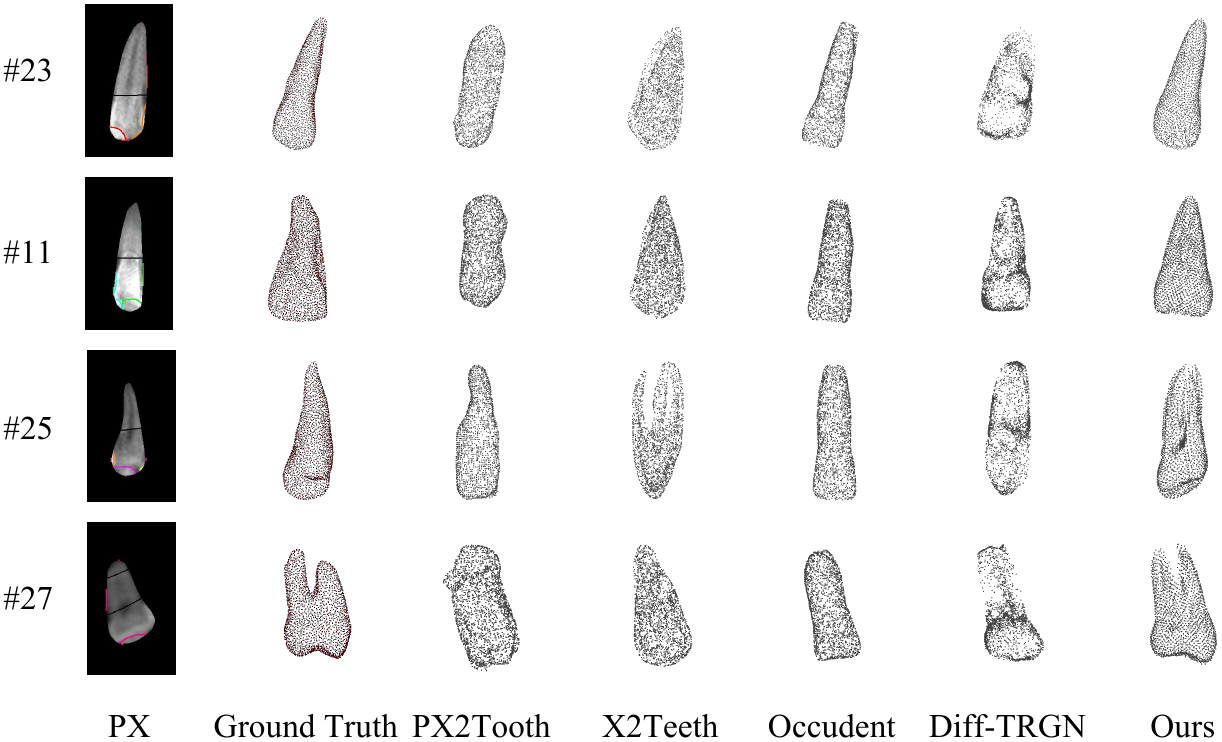}
    \caption{Qualitative comparison of cross-dataset generalization results on representative teeth with different tooth IDs from the full-mouth dataset.
   }
    \label{fig:otter}
\end{figure}

 Compared to the synthesized panoramic radiographs used for training,  real clinical panoramic radiographs generally  exhibit lower image quality and strong interference from adjacent structures. This substantial domain gap leads to varying degrees of performance degradation across all evaluated methods. Nevertheless, PLD-Tooth achieves the lowest Chamfer Distance for both whole-tooth and root reconstruction, as well as the highest F1 and AUC scores, demonstrating superior geometric accuracy and structural completeness under cross-dataset evaluation. 
Although Occudent achieves a lower HD and comparable EMD, Fig.~5 suggests that it captures overall tooth morphology but struggles to recover fine root details.
 These results demonstrate that the learned tooth prior and multimodal conditional generation strategy provide better generalization to real clinical data.

Fig.~\ref{fig:otter} presents qualitative reconstruction results for representative teeth from a full-mouth case. The complex image appearance and severe structural overlap in full-mouth panoramic radiographs make it more difficult to establish an accurate correspondence between individual radiographic observations and their underlying 3D tooth geometries.  Consequently, discrepancies remain in some reconstructed teeth, particularly in curved roots, fine root structures, and apical regions. Despite these challenges, PLD-Tooth recovers plausible overall tooth morphology and reasonable root geometry in most cases, demonstrating the transferability of the learned tooth-shape prior and the two-stage conditional generation framework.


\subsection{Ablation Study}


To validate the effectiveness of each component, we conduct a series of ablation studies, including: (1) replacing latent diffusion with direct point-space diffusion (Point Diffusion), (2) removing either the crown or PX condition (PX-only and Crown-only), (3) replacing the dual cross-attention branches with simple feature concatenation (Global Fusion), and (4) removing the root-aware reconstruction loss (w/o Root Loss). The quantitative results are summarized in Table~\ref{tab:ablation}.

\noindent
\textbf{Effect of Latent-Space Diffusion.}  
PLD-Tooth performs conditional diffusion in the learned latent space  rather than directly generating point clouds. To verify the effectiveness of this choice, we construct a point-space diffusion variant using the same radiographic and crown conditions and the same training protocol. As shown in Table~\ref{tab:ablation}, performing diffusion directly in point-cloud space results in a clear degradation in reconstruction performance. It also incurs substantially greater inference cost:  point-space diffusion requires 0.1586 s per sample, whereas latent-space diffusion sampling takes only 0.0419 s, achieving an approximately 3.8$\times$ speedup.
Direct point-space diffusion must model complex point-level geometric distributions throughout the denoising process, and the learned latent space provides a compact and structured representation of complete tooth geometry. This representation simplifies conditional generation and enables PLD-Tooth to achieve both higher reconstruction accuracy and inference efficiency.

\noindent
\textbf{Effect of Input Modalities.}
PLD-Tooth jointly exploits panoramic radiographs and crown geometry as conditions for complete-tooth generation. To assess their individual contributions, we compare PX-only, Crown-only, and Full Model variants. As shown in Table~\ref{tab:ablation}, the full model achieves the lowest root CD of 0.238, compared with 0.494 for PX-only and 0.284 for Crown-only. This suggests that crown geometry provides patient-specific anatomical constraints, while radiographic evidence offers complementary cues for recovering the unobserved root morphology.

\noindent
\textbf{Effect of Cross-Attention Strategy.}
The proposed framework employs two parallel cross-attention branches to incorporate radiographic and crown conditions into the latent diffusion process. In both branches, the latent token serves as the query, while the radiographic and crown features serve as the keys and values in their respective branches. To evaluate this design, we replace it with a global fusion strategy that concatenates the two conditional features before combining them with the latent representation. As shown in  Table~\ref{tab:ablation}, the proposed cross-attention strategy consistently outperforms global feature concatenation  across all  metrics. By allowing the latent token to selectively aggregate relevant  cues, the proposed strategy provides more effective conditional guidance, resulting in more accurate complete-tooth reconstruction and improved root-geometry recovery.

\noindent
\textbf{Effect of Root-aware Loss.}
The proposed framework employs a root-aware reconstruction loss to provide additional supervision for the clinically important root region. As shown in the last row of Table~\ref{tab:ablation}, compared with the variant trained using only the whole-tooth reconstruction objective, the full model maintains consistent overall reconstruction performance while further reducing the root Chamfer Distance from 0.243 to 0.238. This result demonstrates that root-specific supervision effectively refines the root geometry without compromising whole-tooth reconstruction quality.


\section{Conclusion}

In this paper, we propose PLD-Tooth, a prior-guided latent diffusion framework for reconstructing complete 3D tooth  from panoramic radiographs and observed crowns. The proposed framework first learns a compact latent representation of complete tooth shapes and then performs conditional generation within the learned latent space. By incorporating both radiographic features and crown geometry, PLD-Tooth effectively exploits complementary multimodal information to reconstruct accurate tooth geometry.
Experiments on the two datasets demonstrate that PLD-Tooth achieves superior performance in both whole-tooth and root reconstruction.
Nevertheless, owing to the lack of depth information and projection ambiguity in panoramic radiographs, discrepancies may remain in root structures, particularly for highly curved roots, complex branching regions, and root apices. Despite these limitations, PLD-Tooth provides clinicians with a convenient way of estimating patient-specific 3D root morphology from routinely available panoramic radiographs and observed crowns, 
thereby providing a supplementary tool for preliminary visualization of tooth-root morphology.
Future work will investigate the incorporation of multi-view radiographs and richer   anatomical information to further improve reconstruction accuracy and clinical applicability.


\section*{Acknowledgments}
This work was supported by the National Natural Science Foundation of China under Grant Nos. 62502337 and 62506245, and the Beijing Natural Science Foundation under Grant No. L2610089.

\bibliography{aaai2027}


\end{document}